\documentclass{article}
\PassOptionsToPackage{table}{xcolor}
\usepackage{iclr2027_conference,times}
\usepackage{xcolor}
\iclrfinalcopy

\usepackage{amsmath,amsfonts,bm}

\def\eqref#1{equation~\ref{#1}}
\def\1{\bm{1}}

\DeclareMathAlphabet{\mathsfit}{\encodingdefault}{\sfdefault}{m}{sl}
\SetMathAlphabet{\mathsfit}{bold}{\encodingdefault}{\sfdefault}{bx}{n}

\usepackage{graphicx}
\usepackage{wrapfig}
\usepackage{booktabs}
\usepackage{multirow}
\usepackage{float}
\usepackage{placeins}
\usepackage{needspace}
\usepackage{amsthm}
\usepackage[hidelinks]{hyperref}
\usepackage{url}

\newfloat{algorithm}{tbp}{loa}
\floatname{algorithm}{Algorithm}
\newtheorem{definition}{Definition}
\newtheorem{theorem}{Theorem}
\newtheorem{proposition}{Proposition}

\newcommand{\CharmPublicAppendixLayout}{}

\title{CHARM: Compressible Hilbert Order Autoregressive Model for Image Generation}
\author{%
  \textbf{Enhan Zhao}$^{1,2}$\quad \textbf{Jingxing Gao}$^{1}$\quad
  \textbf{Sen Ye}$^{1}$\quad \textbf{Yuanrui Zhang}$^{1}$\\[0.25em]
  \textbf{Wei Wu}$^{2}$\quad \textbf{Di He}$^{1,\dagger}$\\[0.5em]
  \normalfont $^{1}$Peking University\qquad $^{2}$Ant International, Ant Group\\[0.25em]
  \normalfont $^{\dagger}$Corresponding author:
  \href{mailto:di_he@pku.edu.cn}{\nolinkurl{di_he@pku.edu.cn}}
}
\hypersetup{
  pdftitle={CHARM: Compressible Hilbert Order Autoregressive Model for Image Generation},
  pdfauthor={Enhan Zhao, Jingxing Gao, Sen Ye, Yuanrui Zhang, Wei Wu, Di He}
}

\begin{document}

\maketitle
\lhead{Preprint}
\begin{abstract}
In this paper, we present CHARM, a \textbf{C}ompressible \textbf{H}ilbert Order \textbf{A}uto\textbf{R}egressive \textbf{M}odel that jointly considers spatial locality and inference efficiency in generation-order design. CHARM adopts the Hilbert order, a recursively constructed traversal that keeps contiguous intervals in the generation sequence spatially concentrated. By introducing the notion of \(\beta\)-H\"older locality, we prove that the Hilbert order achieves the optimal exponent \(\beta=1/2\), which in turn guarantees high local-context coverage. In contrast, raster and diagonal zigzag orders admit only the trivial exponent \(\beta=0\), leaving their worst-case local-context coverage without any non-trivial guarantee. We further show that the Hilbert order naturally induces meaningful spatial blocks for compression. To show this, we introduce a power-of-four partition for any sequence whose
intervals always correspond to square regions at multiple scales under
Hilbert order. Using learned summary tokens to represent each such region with a single KV cache entry, CHARM reduces the attention computation to
\(\mathcal{O}(n^2\log n)\) and KV cache space to
\(\mathcal{O}(\log n)\). On class-conditional ImageNet generation, our
recursively compressed 1.5B model achieves 1.64 FID at 256 resolution
and 1.87 FID at 512 resolution. Across model scales and resolutions, CHARM
improves throughput by up to \(19.75\times\) over matched
uncompressed baselines, achieving a favorable balance between generation
quality and efficiency. Additional experiments show that the same design extends to continuous-latent autoregression.

\end{abstract}

\section{Introduction}
\label{sec:intro}

Autoregressive modeling is the de facto framework for language generation and has recently emerged as a competitive paradigm for image generation alongside diffusion models \citep{sohl2015deep,song2019generative,ho2020denoising,song2020denoising,song2020score,nichol2021improved}. In autoregressive image generation, an image is first partitioned into patches, and the model is trained to predict or generate each patch conditioned on previous ones \citep{van2017neural,razavi2019generating,esser2021taming,ramesh2021zero,sun2024autoregressive,yu2024randomized}.

Applying the autoregressive paradigm to image generation faces two challenges. First, generation is computationally expensive: with a standard KV cache, autoregressive decoding over an \(n\times n\) grid requires \(\mathcal{O}(n^4)\) attention computation and \(\mathcal{O}(n^2)\) peak KV cache space, sharply limiting generation efficiency at high resolutions. Second, the generation order, which determines how much neighboring patches around the current location have already been generated and are available as context, serves as an important inductive bias for image generation. Many classical order strategies suffer from inherent limitations. For example, raster order is widely regarded as suboptimal \citep{tian2024visual,he2025neighboring}, as it introduces abrupt spatial jumps at row boundaries.

In this paper, we present CHARM, a
\textbf{C}ompressible \textbf{H}ilbert Order \textbf{A}uto\textbf{R}egressive
\textbf{M}odel for image, which jointly considers spatial locality
and inference efficiency in generation-order design. CHARM generates image patches according to the Hilbert order, a recursively constructed traversal that forms a continuous path over the two-dimensional image grid. Its key property is that contiguous segments of the generation sequence remain spatially concentrated. First, we formalize this property using two notions: local-context coverage and \(\beta\)-Hölder locality. Local-context coverage quantifies how many neighboring patches around the current location have already been generated, and \(\beta\)-Hölder locality yields an explicit lower bound on this quantity. We then prove that Hilbert order achieves the optimal exponent \(\beta=1/2\), whereas the commonly
used raster and diagonal zigzag orders satisfy only the trivial case
\(\beta=0\). This establishes the Hilbert order as a principled approach to preserving spatially relevant context when flattening an image into a one-dimensional generation sequence, rather than treating the generation order as a purely empirical design choice.

\begin{wrapfigure}{r}{0.50\textwidth}
    \vspace{-6pt}
    \centering
    \includegraphics[width=\linewidth]{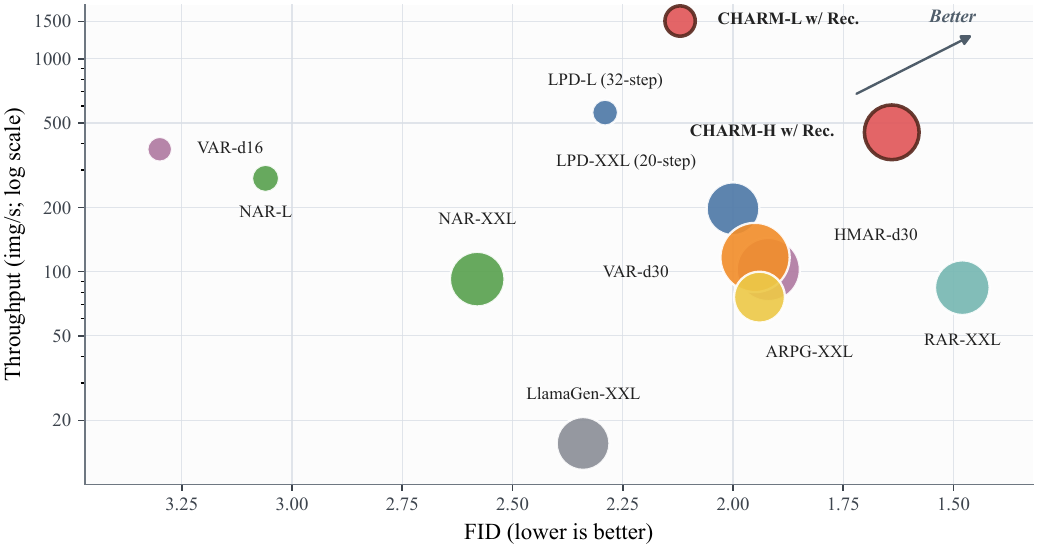}
    \caption{Generation quality versus throughput for L- and H-scale
    discrete-token models on ImageNet-256. Lower FID is placed farther to the
    right, throughput is shown on a \emph{logarithmic scale}, and circle area is
    proportional to model parameter count. Throughput is measured with
    classifier-free guidance on a single NVIDIA B200.}
    \label{fig:quality-throughput-256}
    \vspace{-5pt}
\end{wrapfigure}

Another key advantage of CHARM is that the recursive structure of the Hilbert order naturally induces a compressible representation of spatial context in images. We first introduce a power-of-four partitioning algorithm that applies to sequences of arbitrary length and can be maintained efficiently on the fly. We then show that, under the Hilbert order, the resulting partition intervals always correspond to square image regions at multiple spatial scales. These square regions provide natural spatial units for representing image context: larger-scale regions typically correspond to earlier generated tokens that are more likely to lie farther from the current position and can therefore be represented by coarser summaries, whereas smaller-scale regions correspond to more recently generated neighboring tokens and are retained at finer resolution to preserve detailed local information. Building on these advantages, we associate each region, rather than each individual token, with a single KV cache entry and develop an effective method that uses additional summary tokens to learn and update these entries. We prove that this algorithm reduces the attention computation from \(\mathcal{O}(n^4)\) to
\(\mathcal{O}(n^2\log n)\), while reducing the peak KV cache memory from
\(\mathcal{O}(n^2)\) to \(\mathcal{O}(\log n)\).

We evaluate CHARM on class-conditional ImageNet generation with a discrete VQ
tokenizer at 256 and 512 resolutions. Our uncompressed 1.5B-parameter model
achieves 1.56 and 1.78 FID, while recursive compression retains FIDs of 1.64
and 1.87 and improves throughput by \(5.37\times\) to
\(19.75\times\) across model scales and resolutions. At both resolutions,
CHARM provides better generation quality and higher throughput than prior
state-of-the-art parallel AR methods
\citep{zhang2025locality,li2025autoregressive} and
VAR~\citep{tian2024visual}. Controlled ablations show that Hilbert order
outperforms other fixed scan orders, compression better preserves quality at
larger model scales, and CHARM extends to continuous-latent autoregression.

\section{Related Work}
\label{sec:related}

\noindent\textbf{Autoregressive image generation.}
Autoregressive image models generate an image as a sequence of patches, with
each patch conditioned on previously generated patches
\citep{van2016pixel,van2016conditional,parmar2018image,chen2020generative}.
Because directly modeling patch pixels is difficult, VQ-VAE and VQGAN encode
image patches as discrete image tokens
\citep{van2017neural,razavi2019generating,esser2021taming,yu2021vector,zheng2022movq}.
These tokenized representations support both autoregressive generation
\citep{ramesh2021zero,yu2022scaling} and masked-token generation \citep{chang2022maskgit,weber2024maskbit}.
More recent decoder-only autoregressive models show that standard next-token
prediction scales effectively to discrete image generation
\citep{sun2024autoregressive,yu2024language}. Continuous
autoregressive models instead represent each patch as a continuous image token,
typically use a diffusion prediction head at each generation step, and are
trained with diffusion loss
\citep{Li2024AutoregressiveIG,fan2025fluid,yu2025frequency,hang2025fast,
ke2026hyperspherical}.

\noindent\textbf{Generation order and efficient decoding.}
Because image patches are arranged in two dimensions but generated as a
one-dimensional sequence, the generation order determines which neighboring
patches have already been generated and are available as context. Prior work
explores several order strategies and generation schedules
\citep{liu2024customize,ren2025beyond}. VAR uses next-scale
prediction and thereby changes both the generation order and granularity
\citep{tian2024visual}. Direction-aware and neighboring autoregressive models
treat raster order as suboptimal and empirically design alternative generation
orders \citep{xu2025direction,he2025neighboring}. Randomized-order models
explore random orders during training or generation
\citep{yu2024randomized,pang2025randar,lee2026spanning}. Parallel autoregressive methods
generate multiple image tokens at each decoding step to improve generation
efficiency \citep{wang2025parallelized,li2025autoregressive,
zhang2025locality,kumbong2025hmar}. Other approaches improve efficiency through
alternative backbones~\citep{li2024scalable} or adaptive
tokenization~\citep{srivastava2026dpar,chen2026soft,miwa2501one}.
A complementary way to speed up autoregressive decoding is to reduce the size
of the KV cache. Both cache compression and selective retention have been
widely studied in language models~\citep{zhang2025long,zhang2024cam,zhang2023h2o}.
For image generation, CHARM exploits the multiscale structure of a fixed
Hilbert order to recursively summarize the KV cache entries of completed regions.

\noindent\textbf{Hilbert order and its properties.}
Classical space-filling curves construct continuous mappings from a
one-dimensional interval onto a two-dimensional region, with the Hilbert curve
being a canonical example \citep{hilbert1935stetige,sagan2012space}. Its
finite-resolution approximation induces the discrete Hilbert order used to
traverse image patches. The Hilbert curve is constructed recursively from
transformed copies of its lower-order approximation. This recursive and
self-similar construction closely relates it to fractal geometry and naturally
organizes image regions across multiple spatial scales \citep{li2025fractal}.
For autoregressive image generation, these properties are particularly useful:
locality concentrates previously generated context around the current patch,
while the multiscale structure allows completed regions to be represented by
summary tokens and their KV cache entries to be compressed.

\section{Method}
\label{sec:method}

\subsection{General Framework}
\label{sec:method:ar-modeling}
Without loss of generality, let $\mathbf{x}$ be an image of size $D \times D$, partitioned into non-overlapping patches of size $k \times k$. We denote the resulting patches by $\mathbf{x}=\{\mathbf{x}_{i,j}\}$, where $i=1,\ldots,D/k$ and $j=1,\ldots,D/k$ index the row and column of each patch, respectively. Let $n=D/k$ be the number of rows/columns; then the total number of patches is $n^2$. We define a scan order function $\pi$ as a bijective mapping from a one-dimensional sequence index to two-dimensional patch coordinates.
\begin{equation}
    \pi:\{1,\ldots,n^2\}\rightarrow\{1,\ldots,n\}\times\{1,\ldots,n\}.
    \label{eq:scan-order-bijection}
\end{equation}
This order serves as the generation order in autoregressive generation, i.e.,
at step \(t\), the model generates the patch \(\mathbf{x}_{\pi(t)}\),
conditioned on all previously generated patches
\(\mathbf{x}_{\pi(<t)}=(\mathbf{x}_{\pi(1)},\ldots,\mathbf{x}_{\pi(t-1)})\).
Thus, for a fixed \(\pi\), the autoregressive model factorizes the image distribution as
\begin{equation}
    P_\mathbf{x}(\mathbf{x};\pi)
    =
    \prod_{t=1}^{n^2}
    p_\mathbf{x}\!\left(
        \mathbf{x}_{\pi(t)}
        \mid
        \mathbf{x}_{\pi(<t)}
    \right).
    \label{eq:patch-ar-factorization}
\end{equation}
In practice, directly modeling patch pixels is challenging. We therefore follow
discrete autoregressive image generation and use a pre-trained
vector-quantized (VQ) tokenizer to first map image patches into latent representations (tokens); the autoregressive model is then
trained to generate these latent tokens sequentially; and the generated latent tokens are decoded back into the image space
\citep{van2017neural,razavi2019generating,esser2021taming,chang2022maskgit,
sun2024autoregressive,yu2024randomized,tian2024visual}. Because
\(\mathbf{z}_{i,j}\) represents patch \(\mathbf{x}_{i,j}\),
Eq.~\ref{eq:patch-ar-factorization} can equivalently be written as
\begin{equation}
    P_\mathbf{z}(\mathbf{z};\pi)
    =
    \prod_{t=1}^{n^2}
    p_\mathbf{z}\!\left(
        \mathbf{z}_{\pi(t)}
        \mid
        \mathbf{z}_{\pi(<t)}
    \right).
    \label{eq:latent-ar-factorization}
\end{equation}
The model parameterizes each conditional factor as a categorical distribution
over the codebook and is trained with categorical negative log-likelihood
\citep{sun2024autoregressive,yu2024randomized,tian2024visual}. We use \emph{token} and \emph{patch} interchangeably when unambiguous. Moreover, methods
such as raster order and diagonal zigzag order define scan orders for grids of
arbitrary \(n\). We refer to these size-agnostic methods as scan-order
strategies.

\subsection{Coverage, Locality and Hilbert Order}
\label{sec:method:hilbert}

From the viewpoint of autoregressive model, we are interested in
quantifying how much local spatial context has already been generated when
predicting a patch. For any step \(t\), let
\(S(\pi,t)=\{\pi(1),\ldots,\pi(t-1)\}\) denote the set of previously generated patch
positions and let
\(B(\pi(t),r)=\{u\in\{1,\ldots,n\}^2:\|u-\pi(t)\|_\infty\le r\}\)
denote the neighborhood of radius \(r\),
centered at the current patch.
We measure the coverage of available local context by
\begin{equation}
    \mathrm{Cov}_\pi(t,r)
    =
    \frac{|B(\pi(t),r)\cap S(\pi,t)|}
    {|B(\pi(t),r)|}.
    \label{eq:prefix-coverage}
\end{equation}
A higher coverage indicates that more neighboring patches around the current
location have already been generated and are available as context, which
generally facilitates more effective autoregressive prediction. We next show that this metric can be naturally controlled by a classical notion of locality. To better characterize locality across different scales, we first normalize the scan order $\pi$ with respect to the grid size and interpolate the discrete points into a continuous curve in the unit square.
\begin{equation}
\gamma_\pi:[0,1]\rightarrow[0,1]^2 .
\end{equation}
\begin{figure}[htbp]
    \centering
    \begin{minipage}[t]{0.49\linewidth}
        \vspace{0pt}
        \centering
        \includegraphics[height=0.72\linewidth]{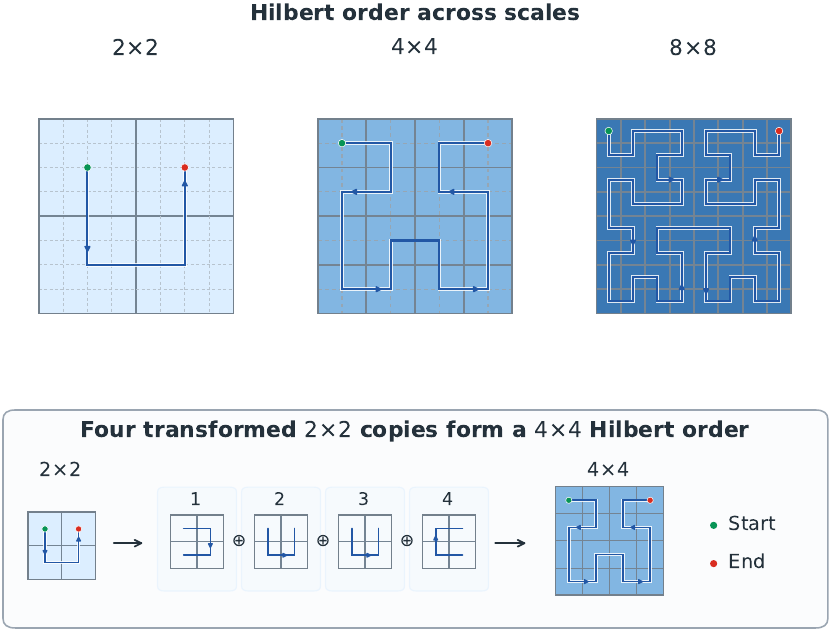}
        \vspace{-0.4em}

        {\small\textbf{(a)} Hilbert order}
    \end{minipage}
    \hfill
    \begin{minipage}[t]{0.49\linewidth}
        \vspace{0pt}
        \centering
        \includegraphics[height=0.72\linewidth]{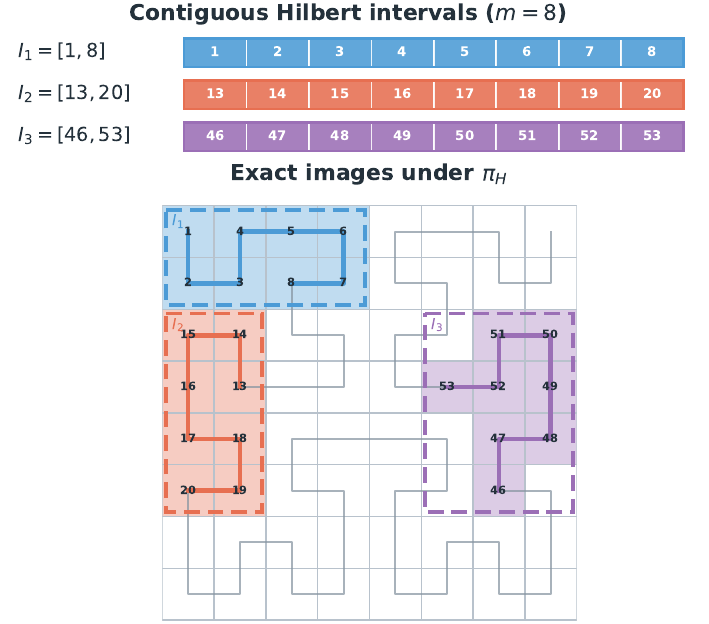}
        \vspace{-0.4em}

        {\small\textbf{(b)} \(1/2\)-H\"older locality}
    \end{minipage}
    \caption{Generation order and locality in CHARM. (a) Hilbert orders at
    increasing grid sizes, with each higher-resolution order assembled from
    transformed lower-resolution copies. (b) Three contiguous intervals of eight
    tokens and their exact images under an $8\times8$ Hilbert order. Each
    colored frame encloses precisely the grid cells visited by its corresponding
    interval.}
    \label{fig:hilbert-order}
    \vspace{-2pt}
\end{figure}

Specifically, for each index $i=1,\ldots,n^2$, let $\pi_i[0]$ and $\pi_i[1]$ denote the two-dimensional output of $\pi(i)$, respectively. We define $\gamma_\pi\left(\frac{i}{n^2}\right)=
\left(\frac{\pi_i[0]}{n},\frac{\pi_i[1]}{n}\right)$, and anchor the left endpoint by $\gamma_\pi(0)=\gamma_\pi\!\left(\frac{1}{n^2}\right)$.
The values of $\gamma_\pi$ between these points are obtained by linear interpolation.  We measure the locality of a contiguous sequence interval by the spatial
diameter of its image. Given an interval \(I=[a,b]\subseteq[0,1]\) of length
\(|I|=b-a\), let \(\gamma_\pi(I)=\{\gamma_\pi(s):s\in I\}\). We define
\begin{equation}
D_{\pi}(I)=
\operatorname{diam}(\gamma_\pi(I))=\sup_{u,v\in \gamma_\pi(I)}\|u-v\|_\infty,
\label{eq:interval-diameter}
\end{equation}
where $\|\cdot\|_\infty$ is the infinity norm.

\begin{definition}[$\beta$-H\"older locality]
\label{def:holder-locality}
Let $\beta\in[0,1]$. A scan order \(\pi\) is said to satisfy
the \(\beta\)-H\"older locality condition if there exists a constant \(C\), independent of \(n\), such that
\begin{equation}
D_{\pi}(I)\le C|I|^\beta
\label{eq:discrete-holder-locality}
\end{equation}
for every interval $I\subseteq[0,1]$.
\end{definition}
The following proposition shows that the H\"older locality condition provides a lower bound for the coverage defined in Equation~\ref{eq:prefix-coverage}. Therefore, an order function with a stronger H\"older locality condition can lead to higher local-context coverage, which is beneficial for autoregressive learning.
\begin{proposition}
\label{prop:holder-coverage}
Suppose that \(\pi\) satisfies the \(\beta\)-H\"older locality condition with
\(\beta>0\) and constant \(C\). For every step \(t\) and patch-grid radius
\(r\), the local-context coverage satisfies
\begin{equation}
    \mathrm{Cov}_\pi(t,r)
    \geq
    \frac{1}{(2r+1)^2}
    \min\!\left\{
        t-1,
        \left\lfloor
            \left(\frac{r}{C n^{1-2\beta}}\right)^{1/\beta}
        \right\rfloor
    \right\}.
    \label{eq:holder-coverage-lower-bound}
\end{equation}
\end{proposition}

Proposition~\ref{prop:holder-coverage} establishes an explicit connection between coverage and locality. While one might expect commonly used scan orders to exhibit strong locality properties with large Hölder exponents, we show that typical scan-order strategies, including raster order and zigzag order, fail to satisfy Definition~\ref{def:holder-locality} for any non-trivial exponent ($\beta>0$). They only satisfy the trivial bound with ($\beta=0$) and ($C=1$). The formal proofs are provided in Appendix~\ref{app:locality-proofs}.

To obtain a scan order with non-trivial Hölder locality, we introduce the Hilbert order, whose construction is defined below.

\begin{definition}[Hilbert order on a dyadic grid]
\label{def:hilbert-order}
For a dyadic-sized \(n\times n\) grid with side length \(n=2^L\), the Hilbert order is a bijection $\pi_H^{(L)}:\{1,\ldots,4^L\}\rightarrow\{1,\ldots,2^L\}^2$. It is defined recursively as follows. The base case is
$\pi_H^{(0)}(1)=(1,1)$. For each level $l\geq1$ and each $i=1,\ldots,4^{l-1}$,
\begin{equation}
\begin{aligned}
    \pi_H^{(l)}(i)
    &=\bigl(\pi_H^{(l-1)}(i)[1],\,\pi_H^{(l-1)}(i)[0]\bigr),\\
    \pi_H^{(l)}(4^{l-1}+i)
    &=\bigl(\pi_H^{(l-1)}(i)[0],\,\pi_H^{(l-1)}(i)[1]+2^{l-1}\bigr),\\
    \pi_H^{(l)}(2\cdot4^{l-1}+i)
    &=\bigl(\pi_H^{(l-1)}(i)[0]+2^{l-1},\,\pi_H^{(l-1)}(i)[1]+2^{l-1}\bigr),\\
    \pi_H^{(l)}(3\cdot4^{l-1}+i)
    &=\bigl(2^l+1-\pi_H^{(l-1)}(i)[1],\,2^{l-1}+1-\pi_H^{(l-1)}(i)[0]\bigr).
\end{aligned}
\label{eq:recursive-hilbert-order}
\end{equation}
\end{definition}

Different from raster order which scans an image line by line, Hilbert order follows a continuous path that recursively folds into nearby regions. Specifically, it traverses one small quadrant, moves to an adjacent quadrant, and repeats this construction at every scale. Consequently, short contiguous segments in the generation sequence tend to correspond to spatially compact regions in the image. Examples of Hilbert orders at different resolutions are shown in Figure~\ref{fig:hilbert-order}(a). An equivalent bit-level
algorithm is provided in Appendix~\ref{app:discrete-hilbert}.

The Hilbert order makes the recent context more spatially concentrated around the current patch. We next prove that it satisfies the best possible H\"older locality exponent.

\begin{theorem}[Optimality of Hilbert order]
\label{thm:hilbert-holder}
The Hilbert scan order over a dyadic grid satisfies the \(\beta=1/2\) H\"older
locality condition with \(C=4\). Furthermore, this exponent is optimal: for
any constants \(C>0\) and \(\beta>1/2\), and for any scan-order strategy
$\pi$, there exists a size \(n\) and an interval \(I\subseteq[0,1]\) such that $D_{\pi}(I)>C|I|^\beta$.

\end{theorem}

The proof of Theorem~\ref{thm:hilbert-holder} is given in Appendix~\ref{app:locality-proofs}. Combining this result with Proposition~\ref{prop:holder-coverage}, and
substituting \(\beta=1/2\) and \(C=4\), gives the following coverage bound for
Hilbert order:
\begin{equation}
    \mathrm{Cov}_{\pi_H}(t,r)
    \geq
    \frac{1}{(2r+1)^2}
    \min\!\left\{t-1,\left\lfloor\frac{r^2}{16}\right\rfloor\right\}.
\label{eq:hilbert-coverage-c4}
\end{equation}

\subsection{Compressible Autoregressive Modeling in Hilbert Order}
\label{sec:method:compressible-ar}

The inefficiency of autoregressive generation primarily stems from the ever-growing KV cache for long sequences; compressing this cache can therefore improve generation
efficiency, but often at the cost of degraded generation quality. In this section, we show that the locality property of the Hilbert order naturally enables effective KV cache management. We first construct an explicit partition of the generation sequence at any generation step and demonstrate that it induces a multi-scale hierarchy of spatial quadrants under Hilbert order, providing a natural structure for cache compression.

\begin{definition}[Power-4 partition]
\label{def:prefix-partition}
For any step $t$, we construct the interval stack
$\mathrm{Partition}(t)$ from left to right. Starting from the first
index, we take the longest interval whose length is a power of $4$.
We then repeat the same procedure on the remaining suffix until all $t$
indices are covered.
\end{definition}
We illustrate the power-4 partitioning procedure with an example at $t=31$. At initialization, the longest admissible interval has length $4^2=16$, leaving $31-16=15$ tokens unpartitioned. For the remaining 15 tokens, the largest admissible interval size is $4^1=4$, yielding three intervals of length $4$ and leaving $3$ tokens. Finally, the remaining three tokens are partitioned into three singleton intervals of length $4^0=1$. Thus, the entire sequence is partitioned into seven intervals:
\begin{equation}
\begin{aligned}
    \mathrm{Partition}(31)
    =\bigl\langle\underbrace{[1:16]}_{4^2},\underbrace{[17:20]}_{4^1},\underbrace{[21:24]}_{4^1},
      \underbrace{[25:28]}_{4^1},\underbrace{[29]}_{4^0},\underbrace{[30]}_{4^0},\underbrace{[31]}_{4^0}\bigr\rangle.
\end{aligned}
    \label{eq:prefix-partition-examples}
\end{equation}
Here, \([a:b]:=\{a,a+1,\ldots,b\}\) denotes a discrete index interval.
The following proposition shows that the resulting partition can be maintained efficiently on the fly during autoregressive generation.

\begin{proposition}[On-the-fly stack construction of power-4 partition]
\label{prop:online-stack-construction}
The power-4 partition in Definition~\ref{def:prefix-partition} can be maintained on the fly by a stack. Given \(\mathrm{Partition}(t)\), push the new token as a
singleton interval \([t+1]\) onto the stack (the push step). Whenever the top four intervals are consecutive and have the same length, we pop and replace them with their union (the merge step) and
repeat until no such four intervals remain. The resulting stack is exactly
\(\mathrm{Partition}(t+1)\).
\end{proposition}
For example, consider the update from \(t=31\) to \(t=32\). Starting from
Equation~\ref{eq:prefix-partition-examples}, we push \([32]\). The first merge
replaces \([29],[30],[31],[32]\) with \([29:32]\). A second merge replaces
\([17:20],[21:24],[25:28],[29:32]\) with \([17:32]\), giving
\(\mathrm{Partition}(32)=\langle[1:16],[17:32]\rangle\).

\begin{figure}
    \centering
    \includegraphics[width=\linewidth]{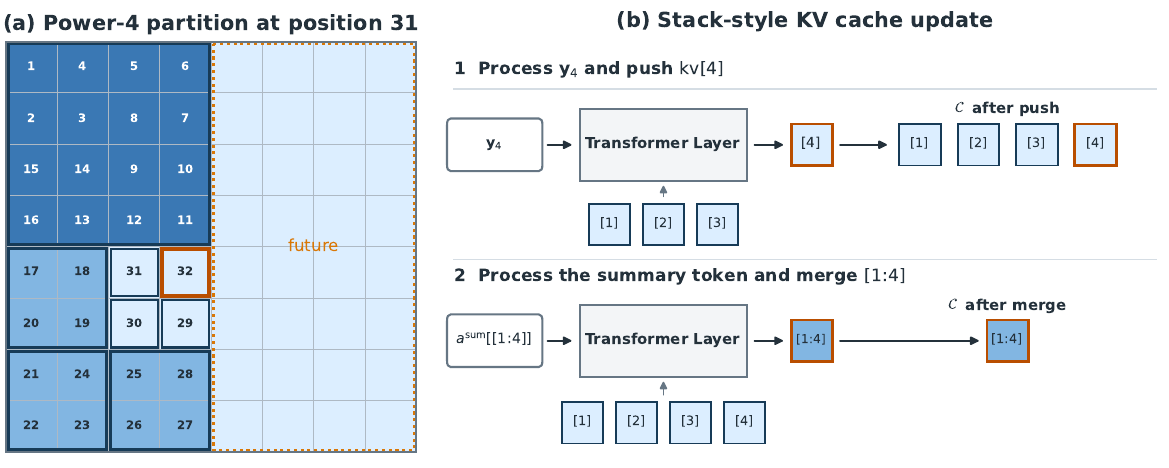}
    \caption{(a) Construction of the power-4 partition at position 31
    on an $8\times8$ image under Hilbert traversal. We can see that every interval
    corresponds to a square spatial region, and together they form a
    multiscale partition. Fill colors distinguish interval scales, while black
    borders indicate interval boundaries. (b) Stack-style KV cache update for the
    first four image tokens. After processing
    $\mathbf{y}_4$, we push $\mathrm{kv}[4]$ into the KV cache. The resulting four entries trigger a merge: we feed a summary token into the model to obtain
    $\mathrm{kv}[[1:4]]$, which replaces the four original KV cache entries.}
    \label{fig:recursive-context-token32}
    \vspace{-2pt}
\end{figure}

\textbf{Multi-scale structure of the power-4 partition under Hilbert order.}
The power-4 partition has an exact spatial
interpretation under the Hilbert order \(\pi_H^{(L)}\). It is easy to prove that
Definition~\ref{def:hilbert-order} gives
\begin{equation}
    A=[a:b]\in\mathrm{Partition}(t)\Longrightarrow
    \{\pi_H^{(L)}(u):u\in A\}
    \text{ forms a }\sqrt{|A|}\times\sqrt{|A|}\text{ square}.
    \label{eq:prefix-partition-square}
\end{equation}
Figure~\ref{fig:recursive-context-token32}(a) visualizes this multi-scale spatial correspondence. At any step, older information that is spatially farther from the current generation patch is organized into larger-scale units and can be compressed into coarser representations, while recently generated patches near the current patch are retained at a finer scale.

\textbf{Multi-scale KV cache compression.}
Unlike conventional Transformers, which associate each token with a separate KV cache entry, we associate each interval \(A\in\mathrm{Partition}(t)\) with a single KV cache entry. This reduces the number of cached keys and values, thereby lowering the computational cost of attention. Below, we describe how the KV cache is maintained and analyze the resulting computational cost.

For simplicity and ease of presentation, we describe the method at the level of a single Transformer layer. Specifically, we explain how to maintain the proposed KV cache within one layer during training and inference; the same strategy can be applied independently to all other layers. Under Hilbert order, we write \(\mathbf{y}_t:=\mathbf{z}_{\pi_H^{(L)}(t)}\) for the image token generated at step \(t\). Without loss of generality, we denote by \(\mathrm{kv}[A]\) the key--value pair associated with an interval \(A\in\mathrm{Partition}(t)\), and by \(\mathcal{C}\) the compressed KV cache maintained with stack-style updates. Its entries are ordered by the partition and jointly read by attention; push and pop below denote only logical updates. For a singleton interval \([t]\), we abbreviate \(\mathrm{kv}[[t]]\) as \(\mathrm{kv}[t]\). At generation step \(t\), after \(\mathbf{y}_t\) is generated, we feed it into the Transformer and obtain \(\mathrm{kv}[t]\). We then update the cache according to
\begin{equation}
    \mathcal{C}.\mathrm{push}\!\left(\mathrm{kv}[t]\right).
    \label{eq:token-cache-push}
\end{equation}
If the interval update from $\mathrm{Partition}(t-1)$ to $\mathrm{Partition}(t)$ triggers no merge, the KV cache update is complete. Otherwise, when a merge is triggered, we remove the KV entries associated with the intervals to be merged and replace them with a single KV entry that summarizes their union. Specifically, this merged KV entry is obtained by additionally feeding a special summary token into the Transformer and restricting its attention to the KV entries being merged. The key and value representations at the summary token position are then used as $\mathrm{kv}[A]$, i.e.,
\begin{equation}
    \mathcal{C}.\mathrm{pop}(4);\quad
    \mathcal{C}.\mathrm{push}\!\left(\mathrm{kv}[A]\right).
    \label{eq:summary-cache-update}
\end{equation}
This compression is performed on the fly. For example, suppose
\(\mathbf{y}_1,\mathbf{y}_2,\mathbf{y}_3\) have been generated and processed, as illustrated in Figure~\ref{fig:recursive-context-token32}(b).
At this point,
\(\mathrm{Partition}(3)=\langle[1],[2],[3]\rangle\), and the compressed KV cache is
\(\mathcal{C}=\langle\mathrm{kv}[1],\mathrm{kv}[2],\mathrm{kv}[3]\rangle\).
Processing \(\mathbf{y}_3\) produces a hidden
state, which is passed to the prediction head to predict \(\mathbf{y}_4\).
After \(\mathbf{y}_4\) is generated and processed,
the singleton interval \([4]\) is pushed onto the partition stack, yielding
\(\langle[1],[2],[3],[4]\rangle\). Since these four consecutive intervals have the same length, they trigger a merge, resulting in \(\mathrm{Partition}(4)=\langle[1:4]\rangle\). Correspondingly,  \(\mathrm{kv}[4]\) is first appended to \(\mathcal{C}\).  As the merge is triggered, we additionally feed a summary token into the model to obtain the summarized entry
 \(\mathrm{kv}[[1:4]]\). The four original KV entries are then replaced by this summarized entry according to Equation~\ref{eq:summary-cache-update}. The hidden state of this summary
token is then used to predict \(\mathbf{y}_5\). Algorithm~\ref{alg:charm-cache-update} summarizes the online cache update.

\begin{algorithm}[H]
    \centering
    \caption{Stack-style KV cache update during CHARM inference.}
    \label{alg:charm-cache-update}
    \small
    \setlength{\tabcolsep}{4pt}
    \renewcommand{\arraystretch}{1.04}
    \begin{tabular}{@{}r p{0.88\linewidth}@{}}
        \toprule
        & \textbf{Input:} grid side \(n\) and image tokens \(\mathbf{y}_t\)
        generated online in Hilbert order \(\pi_H^{(L)}\). \\
        \midrule
        1 & Initialize the interval stack as empty and set
        \(\mathcal{C}\leftarrow\langle\,\rangle\). \\
        2 & \textbf{for} \(t=1,\ldots,n^2\) \textbf{do} \\
        3 & {\setlength{\leftskip}{1.2em}After \(\mathbf{y}_t\) is generated,
        process its input embedding against \(\mathcal{C}\) to obtain
        \(\mathrm{kv}[t]\). Append \([t]\) to the interval stack and execute
        \(\mathcal{C}.\mathrm{push}(\mathrm{kv}[t])\).\par} \\
        4 & {\setlength{\leftskip}{1.2em}\textbf{while} the top four intervals
        \(A_1,\ldots,A_4\) in the interval stack are mergeable under the
        partition rule above and \(4|A_1|<n^2\) \textbf{do}\par} \\
        5 & {\setlength{\leftskip}{2.4em}Set
        \(A\leftarrow A_1\sqcup\cdots\sqcup A_4\), append and process the
        summary token for \(A\), and obtain \(\mathrm{kv}[A]\).\par} \\
        6 & {\setlength{\leftskip}{2.4em}Replace
        \(A_1,\ldots,A_4\) in the interval stack by \(A\),
        execute \(\mathcal{C}.\mathrm{pop}(4)\) followed by
        \(\mathcal{C}.\mathrm{push}(\mathrm{kv}[A])\) as in
        Equation~\ref{eq:summary-cache-update}.\par} \\
        7 & {\setlength{\leftskip}{1.2em}\textbf{end while}\par} \\
        8 & \textbf{end for} \\
        \bottomrule
    \end{tabular}
\end{algorithm}

\textbf{Efficiency.}
The power-4 partition contains \(\mathcal{O}(\log n)\) intervals, so each of
the \(n^2\) image tokens attends to \(\mathcal{O}(\log n)\) cached entries.
Across all scales, CHARM inserts \(\mathcal{O}(n^2)\) summary tokens, each of
which attends to only four child entries. Accounting for both components gives
\begin{equation}
    \mathcal{O}(n^2\log n)
    +\mathcal{O}(n^2)
    =\mathcal{O}(n^2\log n).
    \label{eq:charm-generation-complexity}
\end{equation}
Compared with standard AR using a KV cache, CHARM therefore reduces
generation complexity from \(\mathcal{O}(n^4)\) to
\(\mathcal{O}(n^2\log n)\), and the peak per-image KV cache from
\(\mathcal{O}(n^2)\) to \(\mathcal{O}(\log n)\). Detailed derivations are
provided in Appendix~\ref{app:complexity}.

\textbf{Training and implementation.}
Training follows the same processing order as inference: image tokens are
interleaved with the summary tokens triggered by online cache merges. A fixed
sparse attention mask reproduces the visibility pattern induced by the compressed KV cache in
Algorithm~\ref{alg:charm-cache-update}, allowing parallel training.
Appendix~\ref{app:token-summary-details} specifies the input parameterization,
predictor alignment, training-time attention mask, and KV cache
implementation.

\section{Experiments}
\label{sec:experiments}

We evaluate CHARM on class-conditional ImageNet generation~\citep{deng2009imagenet} to answer two questions: First, \emph{can Hilbert order outperform other scan-order strategies for autoregressive image generation?} Second, \emph{can the resulting spatial structure be exploited to substantially improve practical generation throughput?} We present the main results below. Model, optimization, guidance, and evaluation details are provided in Appendix~\ref{app:experimental-details}.

\subsection{Main Results}
\label{sec:exp:main}
We study both discrete VQ-token and continuous-token autoregressive settings. Throughout this section, \emph{CHARM} denotes fixed Hilbert-order generation without compression, \emph{CHARM w/ L1} uses one-level summary token compression, and \emph{CHARM w/ Rec.} recursively compresses completed regions. Our discrete-token experiments follow the protocol of \citet{yu2024randomized}: H-size models are used for the main comparison, while L-size models are used for controlled ablations. For continuous tokens, we adopt the decoder-only autoregressive setting of MAR~\citep{Li2024AutoregressiveIG}. For efficiency, we report saturated throughput, defined as the maximum generator-only sampling rate achieved on a single GPU; hereafter, we refer to it simply as throughput.

Table~\ref{tab:main-results} compares CHARM-H with strong autoregressive image generators on ImageNet at 256 and 512 resolution. Importantly, all CHARM variants at a given resolution differ only in generation order and cache compression. The comparison therefore exposes the quality--efficiency trade-off introduced by CHARM without confounding it with architectural changes.

\textbf{Competitive generation quality.}
Without compression, CHARM-H is competitive with the strongest autoregressive baselines at both resolutions. On ImageNet-256, it obtains an FID of 1.56, second only to RAR-XXL's 1.48 among the methods considered, while outperforming both VAR-d30 variants in FID. At the more challenging 512 resolution, CHARM-H achieves an FID of 1.78, the best result in Table~\ref{tab:main-results}. These results demonstrate that a fixed locality-preserving Hilbert order provides a strong inductive bias for autoregressive image generation, enabling highly competitive generation quality across resolutions.

\begin{table}[!t]
    \centering
    \caption{\textbf{Class-conditional ImageNet-256/512 generation.} We report generation quality together with inference throughput. Throughput is measured with classifier-free guidance on a single NVIDIA B200. Best and second-best values are bold and underlined.}
    \label{tab:main-results}
    \small
    \setlength{\tabcolsep}{4.2pt}
    \renewcommand{\arraystretch}{0.96}
    \begin{tabular*}{\textwidth}{@{\hspace{5pt}\extracolsep{\fill}}lcccccc@{\hspace{5pt}}}
        \toprule
        \multicolumn{2}{c}{Model configuration}
        & \multicolumn{4}{c}{Generation quality}
        & \multicolumn{1}{c}{Efficiency} \\
        \cmidrule(lr){1-2}\cmidrule(lr){3-6}\cmidrule(lr){7-7}
        Method & \#Params & FID \(\downarrow\)
        & IS \(\uparrow\) & Precision \(\uparrow\) & Recall \(\uparrow\)
        & Throughput \(\uparrow\) \\
        \midrule
        \multicolumn{7}{@{}l}{\hspace{5pt}\textbf{ImageNet-256}} \\
        \addlinespace[1pt]
        VAR-d30 \citep{tian2024visual} & 2.0B & 1.92 & 323.1 & \textbf{0.82} & 0.59 & 102.24 \\
        VAR-d30-re \citep{tian2024visual} & 2.0B & 1.73 & \textbf{350.2} & \textbf{0.82} & 0.60 & -- \\
        HMAR-d30 \citep{kumbong2025hmar} & 2.4B & 1.95 & 334.5 & \textbf{0.82} & \underline{0.62} & 116.57 \\
        LlamaGen-XXL \citep{sun2024autoregressive} & 1.4B & 2.34 & 253.9 & 0.80 & 0.59 & 15.58 \\
        NAR-XXL \citep{he2025neighboring} & 1.5B & 2.58 & 293.5 & \textbf{0.82} & 0.57 & 92.21 \\
        RAR-XXL \citep{yu2024randomized} & 1.5B & \textbf{1.48} & 326.0 & 0.80 & \textbf{0.63} & 84.07 \\
        RandAR-XXL \citep{pang2025randar} & 1.4B & 2.15 & 322.0 & 0.79 & \underline{0.62} & -- \\
        ARPG-XXL \citep{li2025autoregressive} & 1.3B & 1.94 & \underline{339.7} & \underline{0.81} & 0.59 & 75.87 \\
        LPD-XXL (20-step) \citep{zhang2025locality} & 1.4B & 2.00 & 337.6 & 0.80 & 0.60 & \underline{197.48} \\
        \cmidrule(lr){1-7}
        CHARM-H (ours) & 1.5B & \underline{1.56} & 333.8 & \textbf{0.82} & 0.60 & 84.07 \\
        CHARM-H w/ L1 (ours) & 1.5B & 1.61 & 313.0 & \underline{0.81} & 0.61 & 191.34 \\
        CHARM-H w/ Rec. (ours) & 1.5B & 1.64 & 317.1 & \underline{0.81} & 0.59 & \textbf{451.42} \\
        \midrule
        \multicolumn{7}{@{}l}{\hspace{5pt}\textbf{ImageNet-512}} \\
        \addlinespace[1pt]
        VAR-d36-s \citep{tian2024visual} & 2.3B & 2.63 & 303.2 & -- & -- & 20.49 \\
        HMAR-d24 \citep{kumbong2025hmar} & 1.3B & 2.99 & 304.1 & -- & -- & 56.27 \\
        ARPG-XL \citep{li2025autoregressive} & 719M & 2.82 & 277.5 & \textbf{0.82} & 0.56 & 35.16 \\
        LPD-XL (48-step) \citep{zhang2025locality} & 752M & 2.10 & \underline{326.0} & 0.80 & \textbf{0.63} & \underline{61.44} \\
        \cmidrule(lr){1-7}
        CHARM-H (ours) & 1.5B & \textbf{1.78} & 311.8 & \underline{0.81} & 0.59 & 7.98 \\
        CHARM-H w/ L1 (ours) & 1.5B & \underline{1.79} & \textbf{329.6} & 0.80 & \underline{0.61} & 27.30 \\
        CHARM-H w/ Rec. (ours) & 1.5B & 1.87 & 311.4 & \underline{0.81} & 0.59 & \textbf{101.70} \\
        \bottomrule
    \end{tabular*}
    \vspace{-2pt}
\end{table}

\textbf{Inference efficiency.} CHARM substantially improves generation efficiency by reducing the active KV cache during autoregressive decoding. This reduction allows larger batches to fit on the same accelerator and consequently increases generation throughput. Importantly, the advantage grows with image resolution: while the standard KV cache scales with the number of generated image tokens, CHARM retains only a logarithmic number of compressed cache entries (Appendix~\ref{app:complexity}). As shown in Table~\ref{tab:main-results}, this difference translates into increasingly larger throughput gains at higher resolutions, making CHARM particularly effective in the regime where autoregressive generation is otherwise most memory-intensive.

More importantly, CHARM trades only a small amount of generation quality for a substantial increase in throughput. Relative to uncompressed CHARM-H, recursive compression changes FID from 1.56 to 1.64 at 256 resolution and from 1.78 to 1.87 at 512---absolute differences of only 0.08 and 0.09, respectively. In return, throughput increases from 84.07 to 451.42 img/s at 256 (\(5.37\times\)) and from 7.98 to 101.70 img/s at 512 (\(12.74\times\)). This operating point is also favorable relative to prior efficient autoregressive generators. Compared with LPD, the fastest prior method reported in Table~\ref{tab:main-results}, CHARM-H w/ Rec. is \(2.29\times\) faster at 256 resolution (451.42 vs.\ 197.48 img/s) while attaining a lower FID (1.64 vs.\ 2.00). At 512 resolution, it remains \(1.66\times\) faster (101.70 vs.\ 61.44 img/s) while improving FID from 2.10 to 1.87.

\textbf{Continuous autoregression.}
We further examine whether CHARM generalizes beyond discrete-token
autoregression. CHARM transfers directly to the decoder-only continuous setting
of MAR, without relying on a discrete codebook. Hilbert order improves the
raster AR baseline from 3.59 to 3.44 FID, confirming that its locality benefit
extends to continuous image tokens. Moreover, both one-level and recursive
compression remain compatible with a diffusion prediction head, achieving 3.78
and 4.07 FID, respectively. These results demonstrate that CHARM's ordering and
compression principles apply across image-token representations and provide a
promising basis for more efficient continuous autoregressive generation.
Complete results are reported in Table~\ref{tab:continuous-results}.

\subsection{Ablation Studies}
\label{sec:exp:analysis}

We next examine the two design choices underlying CHARM: locality-preserving generation order and hierarchical cache compression. Table~\ref{tab:order-ablation} compares different deterministic scan orders, while Table~\ref{tab:compression-ablation} measures the quality-throughput trade-off introduced by one-level and recursive compression.

\begin{table}[!t]
    \centering
    \begin{minipage}[t]{0.49\textwidth}
        \centering
        \caption{\textbf{Ablation on autoregressive order.} L-size models
        without cache compression.}
        \label{tab:order-ablation}
        \small
        \setlength{\tabcolsep}{4pt}
        \renewcommand{\arraystretch}{0.94}
        \begin{tabular}{@{\hspace{3pt}}lcc@{\hspace{3pt}}}
            \toprule
            Scan order & FID \(\downarrow\) & IS \(\uparrow\) \\
            \midrule
            \multicolumn{3}{@{}l}{\hspace{3pt}\textbf{ImageNet-256}} \\
            \addlinespace[1pt]
            Raster & 2.12 & 247.0 \\
            Z-curve (Morton) & 2.18 & 251.2 \\
            Hilbert (CHARM-L) & \textbf{1.83} & \textbf{302.2} \\
            \midrule
            \multicolumn{3}{@{}l}{\hspace{3pt}\textbf{ImageNet-512}} \\
            \addlinespace[1pt]
            Raster & 2.79 & 257.2 \\
            Hilbert (CHARM-L) & \textbf{2.47} & \textbf{299.1} \\
            \bottomrule
        \end{tabular}
        \vspace{-2pt}
    \end{minipage}
    \hfill
    \begin{minipage}[t]{0.49\textwidth}
        \centering
        \caption{\textbf{Ablation on compression strategy.} L-size discrete
        VQ-token models; throughput is reported in img/s.}
        \label{tab:compression-ablation}
        \small
        \setlength{\tabcolsep}{4pt}
        \renewcommand{\arraystretch}{0.96}
        \begin{tabular}{@{\hspace{3pt}}lcc@{\hspace{3pt}}}
            \toprule
            Method & FID \(\downarrow\) & Throughput \(\uparrow\) \\
            \midrule
            \multicolumn{3}{@{}l}{\hspace{3pt}\textbf{ImageNet-256}} \\
            \addlinespace[1pt]
            CHARM-L & \textbf{1.83} & 146.75 \\
            CHARM-L w/ L1 & 1.96 & 822.78 \\
            CHARM-L w/ Rec. & 2.12 & \textbf{1505.21} \\
            \midrule
            \multicolumn{3}{@{}l}{\hspace{3pt}\textbf{ImageNet-512}} \\
            \addlinespace[1pt]
            CHARM-L & 2.47 & 18.70 \\
            CHARM-L w/ L1 & \textbf{2.38} & 63.79 \\
            CHARM-L w/ Rec. & 2.77 & \textbf{369.29} \\
            \bottomrule
        \end{tabular}
        \vspace{-2pt}
    \end{minipage}
\end{table}

\textbf{Ablation on autoregressive order.} For ImageNet-256, we train L-size
models with a fixed scan order throughout and otherwise follow the training
setup of the main experiments. Hilbert achieves an FID of 1.83, a clear
improvement over both raster and Z-curve, and also attains the highest IS
(302.2). The advantage over raster persists on ImageNet-512, where Hilbert reduces FID from 2.79 to 2.47 and raises IS from 257.2 to 299.1.

\textbf{Ablation on compression strategy.} Cache compression introduces a moderate quality--efficiency trade-off. At 256 resolution, one-level and recursive compression increase FID from 1.83 to 1.96 and 2.12, respectively, while substantially reducing the active cache and improving the throuput. A similar pattern holds at 512 resolution, one-level compression attains an FID of 2.38, slightly better than the uncompressed model's 2.47. More importantly, the quality cost of compression decreases substantially with model scale. For the H-size models in Table~\ref{tab:main-results}, recursive compression changes FID by only 0.08 at 256 resolution and 0.09 at 512 resolution, while increasing throughput by \(5.37\times\) and \(12.74\times\), respectively. Together, these results indicate that larger models can enable aggressive cache compression with little degradation in generation quality.
Crucially, this compression is enabled by the locality-preserving structure of the Hilbert traversal: spatially coherent regions are completed in a structured
manner and can therefore be summarized hierarchically once they are no longer needed at full token-level resolution. This synergy between Hilbert ordering and hierarchical compression makes CHARM increasingly favorable as both model capacity and image resolution grow.

\section{Conclusion}
\label{sec:conclusion}

We presented CHARM, an autoregressive image generation framework built around a Hilbert order that jointly accounts for spatial locality and multiscale compressibility. By recursively summarizing completed spatial regions, CHARM substantially accelerates generation while maintaining high generation quality. Its consistent performance across model sizes, together with the increasing efficiency gains at higher resolutions, further demonstrates favorable scaling behavior. We believe that the broader principle of jointly designing generation order and memory compression can extend beyond class-conditional image generation to text-to-image, and video generation, where long structured sequences make locality-aware compression particularly valuable.

\section*{Acknowledgments}
This work was supported by Ant Group Research Intern Program.

\bibliography{references}
\bibliographystyle{iclr2027_conference}

\appendix
\section{Additional Method Details}

\subsection{Hilbert Order}
\label{app:discrete-hilbert}

We give the exact Hilbert order used in the main text. We use
row-column coordinates $(r,c)$ on a square grid, with $(0,0)$ denoting the
upper-left cell. For a grid side length $n=2^L$, define
\begin{equation}
    \mathcal{D}_L=\{0,\ldots,n-1\}^2 .
\end{equation}
The Hilbert order is a permutation
\begin{equation}
    H_L:\{0,\ldots,n^2-1\}\rightarrow \mathcal{D}_L,
    \qquad n^2=4^L .
\end{equation}
For an index $i$, initialize $x=y=0$, $u=i$, and iterate over
$s=1,2,4,\ldots,2^{L-1}$. At each scale, set
\begin{equation}
    r_x=\left\lfloor \frac{u}{2}\right\rfloor \bmod 2,
    \qquad
    r_y=(u\bmod 2)\oplus r_x,
\end{equation}
where $\oplus$ denotes bitwise xor on bits. If $r_y=0$, apply the orientation
update
\begin{equation}
    (x,y)\leftarrow
    \begin{cases}
        (y,x), & r_x=0,\\
        (s-1-y,\,s-1-x), & r_x=1.
    \end{cases}
\end{equation}
Then translate into the selected quadrant,
\begin{equation}
    (x,y)\leftarrow (x+s r_x,\, y+s r_y),
    \qquad
    u\leftarrow \left\lfloor \frac{u}{4}\right\rfloor .
\end{equation}
After the final scale, we define
\begin{equation}
    H_L(i)=(x,y).
\end{equation}
The algorithm above produces $0$-indexed coordinates
$H_L(i)\in\{0,\ldots,n-1\}^2$. For the Hilbert scan order used in the main
text, we shift to the $1$-indexed row--column convention of
Section~\ref{sec:method:hilbert}; the induced discrete traversal is
\begin{equation}
    \pi_H^{(L)}(i)=H_L(i-1)+(1,1),
    \qquad i=1,\ldots,n^2 ,
\end{equation}
so that $\pi_H^{(L)}(i)\in\{1,\ldots,n\}^2$. Under this convention the first
token is always the upper-left cell,
$\pi_H^{(L)}(1)=H_L(0)+(1,1)=(1,1)$.

\subsection{Locality Proofs}
\label{app:locality-proofs}

\begin{proof}[Proof of Proposition~\ref{prop:holder-coverage}]
Fix a prediction step \(t\) and a patch-grid radius \(r\), and define the number
of preceding tokens to be covered as
\begin{equation}
    m^{\star}
    =
    \min\!\left\{
        t-1,
        \left\lfloor
            \left(\frac{r}{C n^{1-2\beta}}\right)^{1/\beta}
        \right\rfloor
    \right\}.
    \label{eq:coverage-proof-count}
\end{equation}
The claim is immediate if \(m^{\star}=0\). Otherwise, consider the normalized
sequence-coordinate interval
\begin{equation}
    I_{t,m^{\star}}
    =
    \left[\frac{t-m^{\star}}{n^2},\frac{t}{n^2}\right],
    \qquad
    |I_{t,m^{\star}}|=\frac{m^{\star}}{n^2}.
    \label{eq:coverage-proof-interval}
\end{equation}
This interval contains the current token and its \(m^{\star}\) immediate
predecessors. Definition~\ref{def:holder-locality} gives
\begin{equation}
    D_\pi(I_{t,m^{\star}})
    \leq
    C\left(\frac{m^{\star}}{n^2}\right)^\beta.
    \label{eq:coverage-proof-holder-bound}
\end{equation}
Because \(\gamma_\pi\) scales patch-grid coordinates by \(1/n\), all
\(m^{\star}\) predecessors are within patch-grid distance
\begin{equation}
    C(m^{\star})^\beta n^{1-2\beta}\leq r
    \label{eq:coverage-proof-radius}
\end{equation}
of \(\pi(t)\). Hence
\(|B(\pi(t),r)\cap S(\pi,t)|\geq m^{\star}\). Since
\(|B(\pi(t),r)|\leq(2r+1)^2\), substituting
Equation~\ref{eq:coverage-proof-count} yields
Equation~\ref{eq:holder-coverage-lower-bound}.
\end{proof}

\begin{proof}[Raster-order counterexample]
Raster order is the row-major scan
\begin{equation}
    \pi_{\mathrm{ras}}(i)
    =
    \left(
    1+\left\lfloor\frac{i-1}{n}\right\rfloor,\,
    1+\bigl((i-1)\bmod n\bigr)
    \right),
    \qquad i=1,\ldots,n^2 .
    \label{eq:app-raster-order}
\end{equation}
Consider the sequence interval connecting
\(\pi_{\mathrm{ras}}(n)=(1,n)\) and
\(\pi_{\mathrm{ras}}(n+1)=(2,1)\). Its normalized sequence length is
\(1/n^2\), while its normalized spatial diameter is at least \(1-1/n\). If
raster order satisfied Definition~\ref{def:holder-locality} for some
\(\beta>0\), then
\begin{equation}
    1-\frac{1}{n}
    \leq
    C\left(\frac{1}{n^2}\right)^\beta
\end{equation}
would have to hold for a constant \(C\) independent of \(n\), which is
impossible as \(n\to\infty\). Since every normalized image lies in the unit
square, raster order satisfies the trivial \(\beta=0\) bound with \(C=1\).
\end{proof}

\begin{proof}[Diagonal-zigzag counterexample]
Diagonal zigzag order scans anti-diagonals of constant \(r+c\) and alternates
direction between successive diagonals. For \(d=1,\ldots,2n-1\), let
\begin{equation}
    S_d=\{(r,c):1\le r,c\le n,\ r+c=d+1\},
    \qquad
    \ell_d=|S_d|=\min(d,2n-d).
\end{equation}
Let \(A_0=0\) and \(A_d=\sum_{a=1}^{d}\ell_a\). For each \(i\), let \(d_i\)
be the unique diagonal satisfying \(A_{d_i-1}<i\le A_{d_i}\), and let
\(o_i=i-A_{d_i-1}-1\). With
\(r_{\min}(d)=\max(1,d+1-n)\) and \(r_{\max}(d)=\min(n,d)\), define
\begin{equation}
    \pi_{\mathrm{zig}}(i)
    =
    \begin{cases}
    \bigl(r_{\min}(d_i)+o_i,\,d_i+1-r_{\min}(d_i)-o_i\bigr),
    & d_i \text{ is even},\\
    \bigl(r_{\max}(d_i)-o_i,\,d_i+1-r_{\max}(d_i)+o_i\bigr),
    & d_i \text{ is odd}.
    \end{cases}
    \label{eq:app-zigzag-order}
\end{equation}
The central anti-diagonal \(d=n\) is visited as one contiguous block of \(n\)
tokens. Its normalized sequence length is \(1/n\), while its normalized spatial
diameter is \((n-1)/n\). If diagonal zigzag order satisfied
Definition~\ref{def:holder-locality} for some \(\beta>0\), then
\begin{equation}
    \frac{n-1}{n}
    \leq
    C\left(\frac{1}{n}\right)^\beta
\end{equation}
would have to hold for a constant \(C\) independent of \(n\), which is
impossible as \(n\to\infty\). Since every normalized image lies in the unit
square, diagonal zigzag order satisfies the trivial \(\beta=0\) bound with
\(C=1\).
\end{proof}

\begin{proof}[Proof of Theorem~\ref{thm:hilbert-holder}]
Let \(H:[0,1]\to[0,1]^2\) be the continuous Hilbert curve obtained from the
same recursive construction. Fix \(u<v\), and choose an integer \(\ell\geq0\)
such that
\begin{equation}
    4^{-(\ell+1)}<v-u\leq4^{-\ell}.
    \label{eq:continuous-hilbert-level-choice}
\end{equation}
The interval \([u,v]\) intersects at most two consecutive level-\(\ell\)
parameter intervals. Their images are two edge-adjacent squares of side length
\(2^{-\ell}\), whose union has \(\ell_\infty\)-diameter at most
\(2^{1-\ell}\). Therefore,
\begin{equation}
    \|H(u)-H(v)\|_\infty
    \leq 2^{1-\ell}
    <4|u-v|^{1/2}.
    \label{eq:continuous-hilbert-bound}
\end{equation}

Up to a common spatial translation, the nodes of
\(\gamma_{\pi_H^{(L)}}\) are the cell centers of the finite Hilbert
construction, so the same two-square argument gives
Equation~\ref{eq:continuous-hilbert-bound} at all interpolation nodes.
Piecewise-linear interpolation preserves this constant: within one segment the
claim follows from linearity, while across segments it follows from convexity
of the norm and concavity of the square root. Consequently, for every interval
\(I\subseteq[0,1]\),
\begin{equation}
    D_{\pi_H^{(L)}}(I)\leq4|I|^{1/2}.
    \label{eq:finite-hilbert-c4}
\end{equation}
Thus Hilbert order satisfies the \(1/2\)-H\"older locality condition with
\(C=4\).
\end{proof}

\begin{proof}[Proof of the optimality part of Theorem~\ref{thm:hilbert-holder}]
Fix any constants \(C>0\) and \(\beta>1/2\). Choose \(n\) large enough so that
\begin{equation}
    \frac{\sqrt{n}-1}{n}
    >
    C\left(\frac{1}{n}\right)^\beta .
    \label{eq:normalized-optimality-choice}
\end{equation}
For any bijective scan order \(\pi_n\), take any contiguous block of \(m=n\)
patches and let \(I\) be its normalized sequence-coordinate interval, so
\(|I|=1/n\). The block contains \(n\) distinct grid cells. If its unnormalized
\(\ell_\infty\)-diameter were smaller than \(\sqrt{n}-1\), then those cells
would lie in an axis-aligned square with fewer than \(n\) cells, impossible.
Therefore its normalized diameter satisfies
\begin{equation}
    D_{\pi_n}(I)
    \geq
    \frac{\sqrt{n}-1}{n}
    >
    C\left(\frac{1}{n}\right)^\beta
    =
    C|I|^\beta .
\end{equation}
Thus for any \(C>0\) and any \(\beta>1/2\), every family of scan orders has a
resolution \(n\) and an interval \(I\) violating the \(\beta\)-H\"older bound.
\end{proof}

\subsection{Generation Complexity}
\label{app:complexity}

We analyze attention-score complexity during sampling. A full self-attention
call over a prefix of length \(m\) costs \(\mathcal{O}(m^2)\), whereas an
incremental query with a standard KV cache costs \(\mathcal{O}(m)\). We omit
constant factors from the number of transformer layers, hidden width, and
conditioning tokens. Let the final latent grid have height and width
\(n=2^L\), so the number of image tokens is \(n^2=4^L\).
We additionally measure KV cache space by the peak number of cached
entries. Each entry contributes one key and one value per Transformer layer, so
restoring batch size, model depth, and KV width only multiplies the reported
space bounds by model-dependent factors. Temporary attention-score matrices and
other activation memory are not counted as KV cache space.

\textbf{Lemma A.1.}
\textit{For a standard latent autoregressive model over an \(n\times n\) latent
grid, generation has attention-score complexity \(\mathcal{O}(n^6)\) when the
entire prefix is recomputed and \(\mathcal{O}(n^4)\) with a standard KV
cache. The standard KV cache contains \(\mathcal{O}(n^2)\) entries at peak.}

\textbf{Proof.}
Without caching, the \(t\)-th generation step recomputes self-attention over
the full prefix of length \(t\). Therefore,
\begin{equation}
    \sum_{t=1}^{n^2}\mathcal{O}(t^2)
    =\mathcal{O}((n^2)^3)
    =\mathcal{O}(n^6).
    \label{eq:uncached-ar-complexity}
\end{equation}
With a standard KV cache, only the new query is evaluated against the \(t\)
cached entries, reducing the cost of step \(t\) to \(\mathcal{O}(t)\). Hence,
\begin{equation}
    \sum_{t=1}^{n^2}\mathcal{O}(t)
    =\mathcal{O}((n^2)^2)
    =\mathcal{O}(n^4).
    \label{eq:cached-ar-complexity}
\end{equation}
Before the final prediction, the cache contains all preceding image token
entries. Its peak space is therefore
\begin{equation}
    \mathcal{M}_{\mathrm{AR}}^{\mathrm{KV}}(n)
    =\mathcal{O}(n^2).
    \label{eq:cached-ar-space}
\end{equation}
The uncached implementation allocates no persistent KV cache; this does not
include the working memory required to recompute the full prefix.
\hfill\(\square\)

\textbf{Lemma A.2.}
\textit{For VAR generation with a geometric resolution schedule and final
\(n\times n\) latent grid, generation has attention-score complexity
\(\mathcal{O}(n^4)\). A scale-wise KV cache contains
\(\mathcal{O}(n^2)\) entries at peak.}

\textbf{Proof.}
Let the \(k\)-th VAR scale have height and width \(n_k=a^{k-1}\), where
\(a>1\) is a constant and \(n_K=n\). At scale \(k\), the transformer attends to
all tokens from the previous and current scales, whose total number is
\begin{equation}
    M_k=\sum_{j=1}^{k} n_j^2
    =
    \sum_{j=1}^{k} a^{2(j-1)}
    =
    \mathcal{O}(a^{2k}).
\end{equation}
Without caching, the attention-score cost at scale \(k\) is
\(\mathcal{O}(M_k^2)=\mathcal{O}(a^{4k})\). With a scale-wise KV cache, the
\(n_k^2\) current-scale queries attend to \(M_k\) cached or current entries,
which also costs
\(\mathcal{O}(n_k^2M_k)=\mathcal{O}(a^{4k})\). Thus caching avoids recomputing
previous keys and values but does not change the asymptotic attention-score
complexity. Summing over all scales gives
\begin{equation}
    \sum_{k=1}^{K}\mathcal{O}(a^{4k})
    =
    \mathcal{O}(a^{4K})
    =
    \mathcal{O}(n^4),
\end{equation}
because \(a^{K-1}=n\) and \(a\) is constant.
The cache stores entries from the generated scales. Even before generating the
final scale, \(M_{K-1}=\Theta(n^2)\); retaining all scales gives
\(M_K=\Theta(n^2)\). Hence the peak KV cache space is
\begin{equation}
    \mathcal{M}_{\mathrm{VAR}}^{\mathrm{KV}}(n)
    =\mathcal{O}(M_K)
    =\mathcal{O}(n^2).
    \label{eq:var-kv-space}
\end{equation}
\hfill\(\square\)

\textbf{Lemma A.3.}
\textit{For CHARM w/ Rec. generation over an \(n\times n\) latent grid,
generation has attention-score complexity
\(\mathcal{O}(n^2\log n)\). The compressed KV cache contains
\(\mathcal{O}(\log n)\) entries at peak.}

\textbf{Proof.}
For CHARM w/ Rec., each newly generated image token attends
to \(\mathcal{C}\), whose entries correspond in order to
\(\mathrm{Partition}(t-1)\), instead of the full generated-token prefix.
Completed intervals are represented by their merged cache entries,
while the unmerged suffix remains visible at finer resolution.
Before predicting token \(t\), write the prefix length \(t-1\) in base four,
\begin{equation}
    t-1=\sum_{l=0}^{L-1} d_l(t-1)4^l,
    \qquad
    d_l(t-1)\in\{0,1,2,3\}.
\end{equation}
The partition contains exactly \(d_l(t-1)\) intervals of length \(4^l\):
singleton intervals represent image tokens, and longer intervals are represented
by summary tokens. Hence the number of cached entries before predicting
\(\mathbf{y}_t\) is
\begin{equation}
    |\mathrm{Partition}(t-1)|
    =\sum_{l=0}^{L-1} d_l(t-1)
    \leq 3L .
\end{equation}
The upper bound is attained immediately before the final image token prediction, when
\(t-1=n^2-1=4^L-1\) and every base-four digit equals three. Therefore,
\begin{equation}
    \max_{1\leq t\leq n^2}|\mathrm{Partition}(t-1)|=3L,
    \qquad
    \mathcal{M}_{\mathrm{CHARM\text{-}Rec.}}^{\mathrm{KV}}(n)
    =\mathcal{O}(\log n),
    \label{eq:recursive-charm-kv-space}
\end{equation}
This bound also includes the constant number of entries transiently created
during a token push or a summary merge.
With this compressed KV cache, each newly generated image token is
processed against only these entries. The total image token computation is therefore
\begin{equation}
    \sum_{t=1}^{n^2}
    \mathcal{O}\!\left(|\mathrm{Partition}(t-1)|+1\right)
    \leq
    \mathcal{O}\!\left(n^2(3L+1)\right)
    =
    \mathcal{O}(n^2\log n).
\end{equation}
It remains to account for summary tokens. Their total number is
\begin{equation}
    \sum_{l=1}^{L-1}4^{L-l}
    =\frac{4^L-4}{3}
    =\mathcal{O}(n^2).
\end{equation}
Each summary token attends only to the four entries it combines, so the total
summary computation is
\(\mathcal{O}(n^2)\). Combining the two terms gives
\begin{equation}
    \mathcal{O}(n^2\log n)+\mathcal{O}(n^2)
    =
    \mathcal{O}(n^2\log n).
\end{equation}
This bound assumes the streaming implementation described in
Section~\ref{sec:method:compressible-ar}, where the cache entries of four
completed equal-length intervals are replaced by a single cache entry representing
their union.
\hfill\(\square\)

\textbf{L1 compression.}
With L1 compression, each completed group of four image tokens contributes
one L1 cache entry, while at most three singleton entries remain. Let
\(\mathrm{Partition}_{\mathrm{L1}}(t-1)\) denote this
interval list before predicting token \(t\). Then
\begin{equation}
    |\mathrm{Partition}_{\mathrm{L1}}(t-1)|
    =\left\lfloor\frac{t-1}{4}\right\rfloor
      +\bigl((t-1)\bmod4\bigr)
    =\Theta(t).
    \label{eq:l1-cover-size}
\end{equation}
Consequently, L1 compression reduces the cache by a constant factor but retains
the standard asymptotic bounds: \(\mathcal{O}(n^4)\) attention-score computation and
\(\mathcal{O}(n^2)\) peak KV cache space.

Table~\ref{tab:appendix-complexity-summary} summarizes the resulting time and
KV cache space bounds.
\begin{table}[htbp]
    \centering
    \caption{Sampling complexity for an \(n\times n\) latent grid. KV cache
    space counts peak cached entries and suppresses model-dependent factors.}
    \label{tab:appendix-complexity-summary}
    \small
    \setlength{\tabcolsep}{5pt}
    \renewcommand{\arraystretch}{1.05}
    \begin{tabular}{@{}lcc@{}}
        \toprule
        Method & Attention-score time & Peak KV cache space \\
        \midrule
        Standard AR, no cache & \(\mathcal{O}(n^6)\) & not used \\
        Standard AR, KV cache & \(\mathcal{O}(n^4)\) & \(\mathcal{O}(n^2)\) \\
        VAR, scale-wise KV cache & \(\mathcal{O}(n^4)\) & \(\mathcal{O}(n^2)\) \\
        CHARM w/ L1, compressed KV cache & \(\mathcal{O}(n^4)\) & \(\mathcal{O}(n^2)\) \\
        CHARM w/ Rec., compressed KV cache & \(\mathcal{O}(n^2\log n)\) & \(\mathcal{O}(\log n)\) \\
        \bottomrule
    \end{tabular}
\end{table}

\subsection{Training Sequence and Compressed KV Cache Implementation}
\label{app:token-summary-details}

This section provides the input parameterization, predictor alignment, and
training-time attention pattern corresponding to the cache-update procedure in
Algorithm~\ref{alg:charm-cache-update}. CHARM uses shifted autoregressive
prediction: the sequence position immediately preceding an image token target
provides its predictor hidden state. After an image token is generated, its input
is appended to the sequence, followed by the summary tokens retained by
Algorithm~\ref{alg:charm-cache-update}.

\textbf{Input parameterization.}
The input embedding of image token \(\mathbf{y}_t\) is
\(E(\mathbf{y}_t)+p^{\mathrm{tok}}_{\pi_H^{(L)}(t)}+s_0\).
For the summary token associated with a completed interval \(A\), let
\(a^{\mathrm{sum}}[A]\) denote its input embedding. We use
\begin{equation}
    a^{\mathrm{sum}}[A]
    =e^{\mathrm{sum}}+p^{\mathrm{sum}}[A]
      +s_{\log_4|A|}.
\end{equation}
Here \(E\) is an embedding lookup for discrete image tokens and a learned
linear projection for continuous image tokens; \(e^{\mathrm{sum}}\) is a
learned summary token embedding. The position embeddings
\(p^{\mathrm{tok}}_{\pi_H^{(L)}(t)}\) and \(p^{\mathrm{sum}}[A]\) identify,
respectively, the image token location and the square spatial region associated
with \(A\). Finally, \(s_l\) is the scale embedding for intervals of length
\(4^l\), with image tokens assigned scale zero.

\textbf{KV cache entries.}
At a fixed Transformer layer, \(\mathrm{kv}[A]\) denotes the KV cache entry
associated with interval \(A\). Following the abbreviation in the main text,
\(\mathrm{kv}[t]\) denotes \(\mathrm{kv}[[t]]\) for a singleton interval
\([t]\). The calligraphic symbol \(\mathcal{C}\) denotes the retained KV entries
at this layer, ordered by \(\mathrm{Partition}(t)\). Push and pop describe only
logical updates; in implementation, these entries are stored in GPU tensors and
jointly accessed by attention. The collection is initialized as empty, and the
updates in Equations~\ref{eq:token-cache-push} and
\ref{eq:summary-cache-update} are applied independently at every layer.

Before processing image token \(\mathbf{y}_t\), the entries of \(\mathcal{C}\)
correspond exactly to \(\mathrm{Partition}(t-1)\), and attention jointly reads
all of them. When processing the summary token
for \(A=A_1\sqcup\cdots\sqcup A_4\), attention reads the four entries
\(\mathrm{kv}[A_1],\ldots,\mathrm{kv}[A_4]\). These entries remain in
\(\mathcal{C}\) until the summary token has been processed; they are then replaced by
\(\mathrm{kv}[A]\).

\textbf{Predictor alignment.}
For image token target \(\mathbf{y}_t\), the predictor hidden state
\(h_t^{\mathrm{pred}}\) comes from the immediately preceding position in the
training sequence. For \(t=1\), this is the final hidden state of the
conditioning sequence. For \(t>1\), the preceding position contains
\(\mathbf{y}_{t-1}\) when no merge follows that token, and otherwise contains
the final summary token processed by the resulting cascaded merges. We denote
the distribution produced by the prediction head as
\(p_\theta(\cdot\mid h_t^{\mathrm{pred}},\pi_H^{(L)}(t))\), which is
conditioned on both the predictor hidden state and the target position. It is
categorical for discrete codes and is parameterized by a diffusion head for
continuous vectors.

\textbf{Parallel training.}
The training sequence interleaves image tokens and summary tokens in the same
order in which they are processed during inference. A fixed sparse attention
mask implements the visibility rules above, allowing the full sequence to be
evaluated in one parallel forward pass. The prediction loss is applied only to
image token targets; summary tokens are not prediction targets, although their
hidden states can predict the following image token.

\subsection{Experimental Details}
\label{app:experimental-details}

\textbf{Discrete VQ-token setting.}
Discrete experiments use the RAR generation pipeline \citep{yu2024randomized}
and standard autoregressive categorical cross entropy over VQ token IDs.
Table~\ref{tab:discrete-config} summarizes the tokenizer, model, and training
configuration used by the reported L- and H-size models.

\begin{table}[htbp]
    \centering
    \caption{Configuration of the discrete VQ-token autoregressive models.}
    \label{tab:discrete-config}
    \small
    \setlength{\tabcolsep}{6pt}
    \renewcommand{\arraystretch}{1.02}
    \begin{tabular}{>{\raggedright\arraybackslash}p{0.28\linewidth}
                    >{\raggedright\arraybackslash}p{0.64\linewidth}}
        \toprule
        Component & Configuration \\
        \midrule
        Image tokenizer
            & Frozen MaskGIT-f16 VQGAN \citep{chang2022maskgit}; codebook size 1024 \\
        ImageNet-256 representation
            & \(16\times16\) latent grid; 256 VQ tokens \\
        ImageNet-512 representation
            & \(32\times32\) latent grid; 1024 VQ tokens \\
        L-size backbone
            & Width 1024, 24 layers, 16 attention heads, MLP width 4096 \\
        H-size backbone
            & Width 1408, 40 layers, 16 attention heads, MLP width 6144 \\
        Training duration
            & 250k steps for ImageNet-256; 200k steps for ImageNet-512 \\
        Batch and hardware
            & Global batch size 2048 on 32 GPUs \\
        Optimizer
            & AdamW, betas \((0.9,0.96)\), weight decay \(0.03\) \\
        Learning-rate schedule
            & Peak LR \(4\times10^{-4}\), 62.5k warmup steps, cosine decay to \(10^{-5}\) \\
        Training stabilization
            & Gradient clipping \(1.0\), bf16 mixed precision, TF32 enabled, no EMA \\
        Classifier-free guidance \citep{ho2022classifier}
            & Class-label dropout \(0.1\) during training \\
        \bottomrule
    \end{tabular}
\end{table}

\textbf{Continuous image token setting.}
We further evaluate CHARM under the decoder-only autoregressive setting of MAR
\citep{Li2024AutoregressiveIG}, where images are represented by continuous
KL-VAE latents and each conditional distribution is parameterized by a DiffLoss
head. MAR reports 4.69 FID for its decoder-only raster baseline with CFG scale
\(3\). We find that CFG scale \(4.5\) performs better in our setting and use it
consistently for all results in Table~\ref{tab:continuous-results}.

All models are trained on ImageNet-1K at \(256\times256\) resolution. We use
the frozen KL-16 VAE from MAR with a stride of 16, which maps each image to a
\(16\times16\) grid of 256 continuous image tokens, each represented by a
16-D KL latent vector. The VAE remains fixed throughout generator training. We
precompute posterior moments for both the original and horizontally flipped
images and select between them with equal probability during training,
corresponding to center-crop and random-horizontal-flip augmentation. Latents
are sampled from the selected posterior moments and scaled by \(0.2325\).

We compare a raster-order baseline with three Hilbert-order variants: CHARM,
CHARM w/ L1, and CHARM w/ Rec. Each continuous image token is linearly
projected to the Transformer dimension, and the resulting predictor hidden
state conditions the MAR cosine DiffLoss head. At inference time, the DiffLoss
sampler generates each token conditioned on its corresponding predictor hidden
state. Table~\ref{tab:continuous-config} summarizes the remaining model and
optimization details.

\begin{table}[htbp]
    \centering
    \caption{Configuration of the continuous image token autoregressive models.}
    \label{tab:continuous-config}
    \small
    \setlength{\tabcolsep}{6pt}
    \ifdefined\CharmPublicAppendixLayout
    \renewcommand{\arraystretch}{0.93}
    \else
    \renewcommand{\arraystretch}{1.02}
    \fi
    \begin{tabular}{>{\raggedright\arraybackslash}p{0.28\linewidth}
                    >{\raggedright\arraybackslash}p{0.64\linewidth}}
        \toprule
        Component & Configuration \\
        \midrule
        AR backbone
            & Width 1024, depth 32, 16 attention heads, MLP ratio 4 \\
        Normalization and dropout
            & LayerNorm \(\epsilon=10^{-6}\); attention/projection dropout \(0.1/0.1\) \\
        Trainable parameters
            & 424.93M for uncompressed raster- and Hilbert-order models; compressed variants add only summary token parameters \\
        DiffLoss head
            & MAR cosine DiffLoss; \texttt{diffloss\_d=3}, \texttt{diffloss\_w=1024},
              \texttt{diffusion\_batch\_mul=4} \\
        Diffusion sampling
            & 100 sampling steps per autoregressive token \\
        Optimizer
            & AdamW, betas \((0.9,0.95)\), weight decay \(0.02\); no decay on bias,
              normalization, or DiffLoss parameters \\
        Learning-rate schedule
            & Base LR \(10^{-4}\), peak LR \(8\times10^{-4}\), 100 warmup epochs,
              then constant; 400 epochs total \\
        Training stabilization
            & Gradient clipping \(3.0\), mixed-precision AMP, EMA rate \(0.9999\) \\
        Batch and hardware
            & Global batch size 2048; 16 B200 GPUs; per-GPU batch size 128 \\
        Classifier-free guidance
            & Class-label dropout \(0.1\) during training \\
        Offline evaluation
            & EMA weights, frozen KL-16 decoder, 50k generated images, and
              100 DiffLoss sampling steps \\
        \bottomrule
    \end{tabular}
\end{table}

\textbf{Evaluation and speed benchmarking.}
Discrete quality evaluation uses 50k generated samples. ImageNet-256 and
ImageNet-512 use the corresponding virtual
labeled reference statistics from the evaluator. Sampling hyperparameters,
including the guidance scale and schedule
\citep{chang2023muse,gao2023masked}, are either kept at the model-size default
or swept separately for FID optimization.
The default L-size sampling setting uses temperature \(1.0\), guidance scale
\(16.0\), and guidance power \(2.75\); the default H setting uses
temperature \(1.02\), guidance scale \(8.0\), and guidance power \(1.2\).
For the guided discrete-token throughput experiments in
Table~\ref{tab:generation-speed}, we benchmark generator-only computation on a
single NVIDIA B200 in bf16, excluding tokenizer decoding and file I/O, and
report the maximum throughput for L- and H-size models at both
resolutions. Prior-method throughput values are remeasured from their official
public implementations under the same hardware, precision, and generator-only
measurement boundary, with classifier-free guidance enabled and each method's
decoding schedule preserved. For each candidate batch size, we use 100 warm-up and 500 timed model
steps. The standard AR baseline uses FlashAttention~\citep{dao2022flashattention} with a
standard KV cache, and its generation code is optimized using
\texttt{torch.compile}, while compressed CHARM models use our compressed KV
cache implementation.

\subsection{Additional Experimental Results}
\label{app:additional-experimental-results}

\begin{figure}[!h]
    \centering
    \ifdefined\CharmPublicAppendixLayout
    \includegraphics[width=0.72\linewidth]{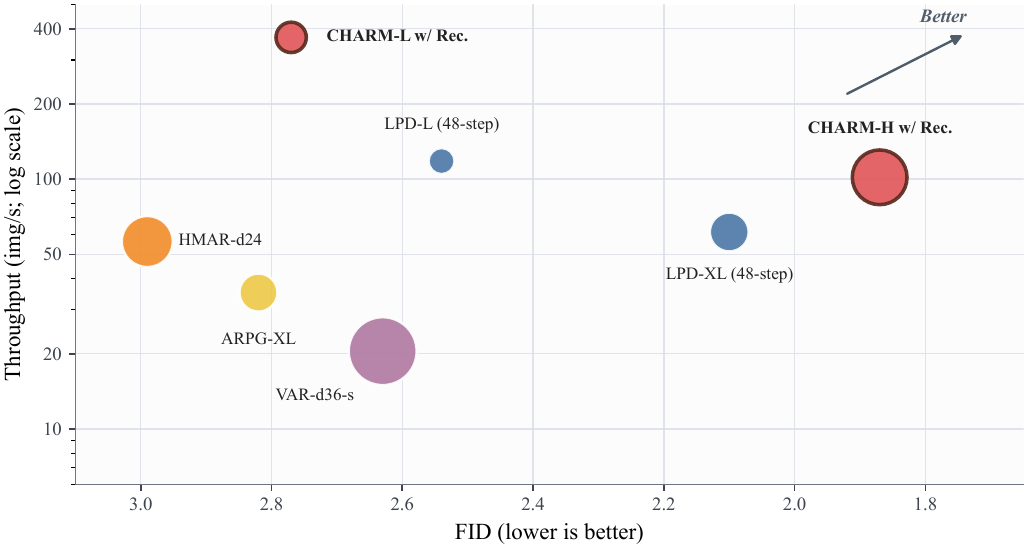}
    \else
    \includegraphics[width=0.94\linewidth]{figures/quality_throughput_512.pdf}
    \fi
    \caption{Generation quality versus throughput for L- and H-scale
    discrete-token models on ImageNet-512. Lower FID is placed farther to the
    right, throughput is shown on a logarithmic scale, and circle area is
    proportional to model parameter count. Throughput is measured with
    classifier-free guidance on a single NVIDIA B200.}
    \label{fig:quality-throughput-512}
\end{figure}

Table~\ref{tab:generation-speed} provides an additional throughput
comparison across model scales and image resolutions. Figure~\ref{fig:quality-throughput-512}
complements the ImageNet-256 comparison in Figure~\ref{fig:quality-throughput-256}
by visualizing the quality--throughput trade-off at 512 resolution.
Table~\ref{tab:continuous-results} reports the complete continuous image token
comparison discussed in the main text.

\begin{table}[htbp]
    \centering
    \caption{Continuous image token results with the decoder-only autoregressive
    setting of MAR on ImageNet-256.}
    \label{tab:continuous-results}
    \small
    \setlength{\tabcolsep}{7pt}
    \renewcommand{\arraystretch}{0.96}
    \begin{tabular}{@{}lccc@{}}
        \toprule
        Method & \#Params & FID \(\downarrow\) & IS \(\uparrow\) \\
        \midrule
        MAR AR baseline (raster) \citep{Li2024AutoregressiveIG}
        & 425M & 3.59 & 262.9 \\
        CHARM-L (Hilbert) & 425M & 3.44 & 259.3 \\
        CHARM-L w/ L1 & 425M & 3.78 & 218.4 \\
        CHARM-L w/ Rec. & 425M & 4.07 & 213.2 \\
        \bottomrule
    \end{tabular}
\end{table}

\begin{table}[htbp]
    \centering
    \ifdefined\CharmPublicAppendixLayout
    \caption{Guided discrete-token generation throughput (img/s) on one NVIDIA B200.}
    \else
    \caption{Detailed throughput of discrete-token generators with
    classifier-free guidance on a single NVIDIA B200.}
    \fi
    \label{tab:generation-speed}
    \small
    \setlength{\tabcolsep}{2.4pt}
    \ifdefined\CharmPublicAppendixLayout
    \renewcommand{\arraystretch}{0.94}
    \begin{tabular*}{\linewidth}{@{\hspace{4pt}\extracolsep{\fill}}lrrrr@{\hspace{4pt}}}
        \toprule
        & \multicolumn{2}{c}{ImageNet-256} & \multicolumn{2}{c}{ImageNet-512} \\
        \cmidrule(lr){2-3}\cmidrule(lr){4-5}
        Method & L-size & H-size & L-size & H-size \\
        \midrule
        LPD & 558.96 & 197.48 & 118.12 & 36.24 \\
        NAR & 274.34 & 92.21 & 20.10 & 10.11 \\
        VAR & 375.83 & 102.24 & 108.21 & 30.41 \\
        HMAR & 395.47 & 116.57 & 117.48 & 56.27 \\
        \midrule
        CHARM & 146.75 & 84.07 & 18.70 & 7.98 \\
        CHARM w/ L1 & 822.78 & 191.34 & 63.79 & 27.30 \\
        CHARM w/ Rec. & \textbf{1505.21} & \textbf{451.42}
                     & \textbf{369.29} & \textbf{101.70} \\
        \bottomrule
    \end{tabular*}
    \par\smallskip
    {\footnotesize\raggedright
    L/H: LPD-L/XXL (official steps: 32/20 at 256, 48/48 at 512),
    NAR-L/XXL, VAR-d16/d30, and HMAR-d16/d30 at 256 or HMAR-d16/d24 at 512.\par}
    \else
    \renewcommand{\arraystretch}{0.94}
    \begin{tabular*}{\linewidth}{@{\extracolsep{\fill}}clc@{\hspace{6pt}}clc@{}}
        \toprule
        \multicolumn{3}{c}{L-size} & \multicolumn{3}{c}{H-size} \\
        \cmidrule(lr){1-3}\cmidrule(lr){4-6}
        Resolution & Method & img/s \(\uparrow\) &
        Resolution & Method & img/s \(\uparrow\) \\
        \midrule
        \multirow{7}{*}{256}
        & LPD-L (32-step) & 558.96
        & \multirow{7}{*}{256} & LPD-XXL (20-step) & 197.48 \\
        & NAR-L & 274.34
        & & NAR-XXL & 92.21 \\
        & VAR-d16 & 375.83
        & & VAR-d30 & 102.24 \\
        & HMAR-d16 & 395.47
        & & HMAR-d30 & 116.57 \\
        \cmidrule(lr){2-3}\cmidrule(lr){5-6}
        & CHARM-L & 146.75
        & & CHARM-H & 84.07 \\
        & CHARM-L w/ L1 & 822.78
        & & CHARM-H w/ L1 & 191.34 \\
        & CHARM-L w/ Rec. & \textbf{1505.21}
        & & CHARM-H w/ Rec. & \textbf{451.42} \\
        \midrule
        \multirow{7}{*}{512}
        & LPD-L (48-step) & 118.12
        & \multirow{7}{*}{512} & LPD-XXL (48-step) & 36.24 \\
        & NAR-L & 20.10
        & & NAR-XXL & 10.11 \\
        & VAR-d16 & 108.21
        & & VAR-d30 & 30.41 \\
        & HMAR-d16 & 117.48
        & & HMAR-d24 & 56.27 \\
        \cmidrule(lr){2-3}\cmidrule(lr){5-6}
        & CHARM-L & 18.70
        & & CHARM-H & 7.98 \\
        & CHARM-L w/ L1 & 63.79
        & & CHARM-H w/ L1 & 27.30 \\
        & CHARM-L w/ Rec. & \textbf{369.29}
        & & CHARM-H w/ Rec. & \textbf{101.70} \\
        \bottomrule
    \end{tabular*}
    \vspace{1pt}

    {\footnotesize LPD decoding steps follow the configurations reported in the
    original paper.}
    \fi
\end{table}

\FloatBarrier

\section{Generated Samples}
\label{app:generated-samples}

\ifdefined\CharmPublicAppendixLayout\else
Figures~\ref{fig:charm-h-discrete-samples-256} and
\ref{fig:charm-h-discrete-samples-512} show samples generated by
CHARM-H w/ Rec. at the two evaluated resolutions.
\fi

\providecommand{\CharmSampleGalleryWidth}{0.80\linewidth}

\begin{figure}[!ht]
    \centering
    \includegraphics[width=\CharmSampleGalleryWidth]{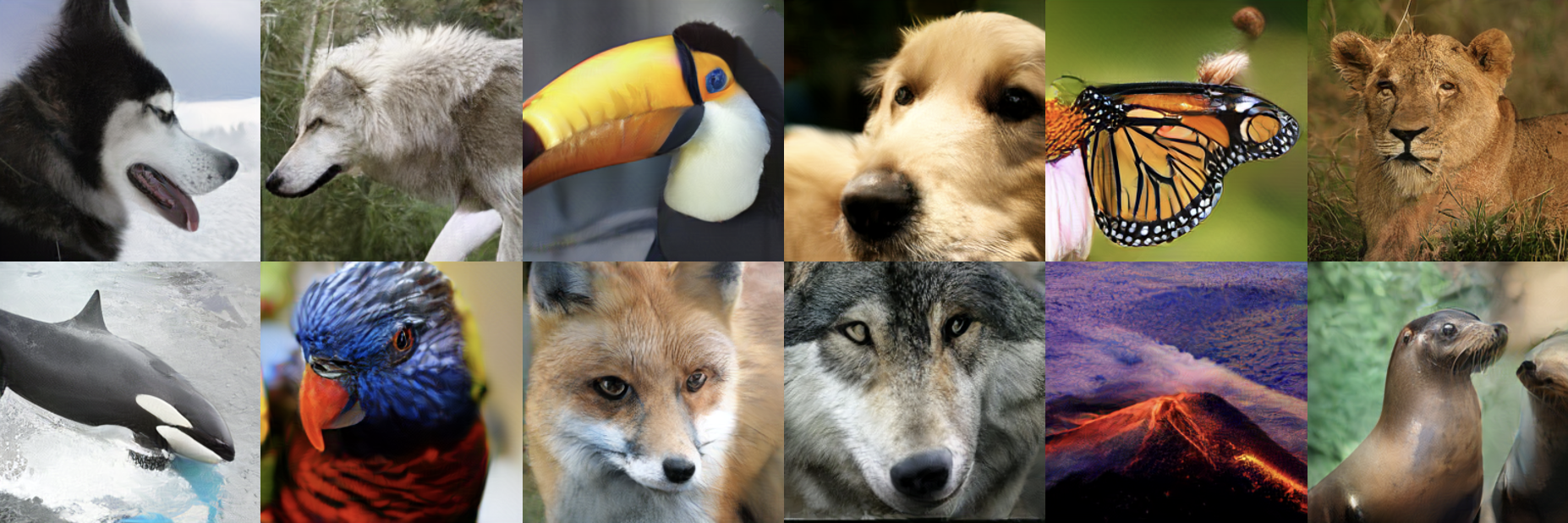}
    \caption{ImageNet samples generated by CHARM-H w/ Rec. in the discrete
    VQ-token setting at $256\times256$ resolution.}
    \label{fig:charm-h-discrete-samples-256}
\end{figure}

\begin{figure}[!ht]
    \centering
    \includegraphics[width=\CharmSampleGalleryWidth]{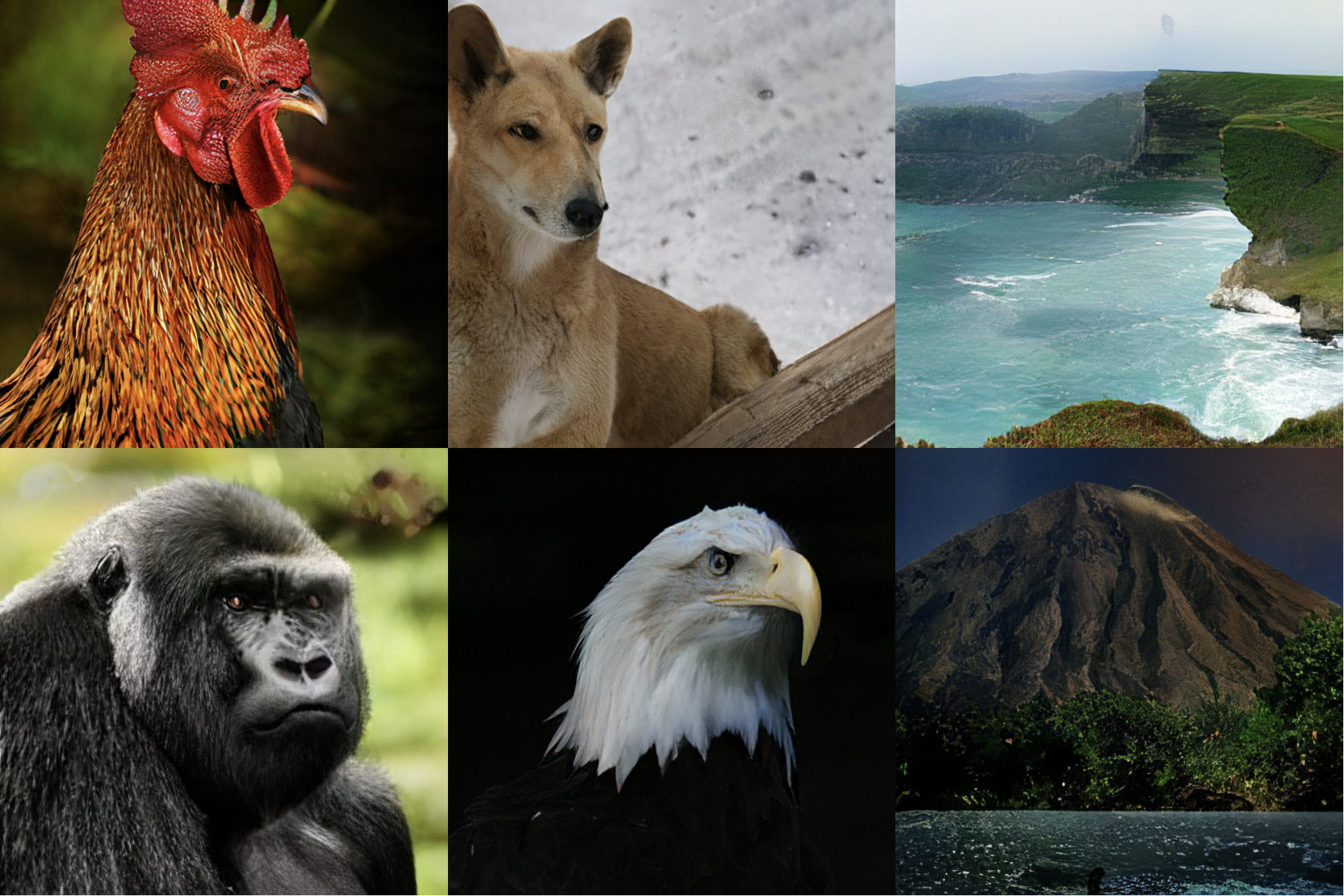}
    \caption{ImageNet samples generated by CHARM-H w/ Rec. in the discrete
    VQ-token setting at $512\times512$ resolution. Each sample is displayed at
    twice the linear size of those in
    Figure~\ref{fig:charm-h-discrete-samples-256}.}
    \label{fig:charm-h-discrete-samples-512}
\end{figure}

\FloatBarrier

\end{document}